%% file: CameraReady2027.tex
\documentclass[letterpaper]{article} 
\usepackage{aaai2027}  
\usepackage[hyphens]{url}  
\usepackage{graphicx} 
\usepackage{natbib}  
\usepackage{caption} 
\usepackage{algorithm}
\usepackage{algorithmic}
\usepackage{amsmath}
\usepackage{amssymb}
\usepackage{multirow}
\usepackage{float}

\usepackage{newfloat}
\usepackage{listings}
\DeclareCaptionStyle{ruled}{labelfont=normalfont,labelsep=colon,strut=off} 
\floatstyle{ruled}
\newfloat{listing}{tb}{lst}{}
\floatname{listing}{Listing}

\usepackage{booktabs}

\title{TIDE: Temporal Intervention-Guided Disentangled Evidence Distillation for Offensive Video Understanding}
\author{
    Yujia Hu\textsuperscript{\rm 2},
    Zeyu Fu\textsuperscript{\rm 4},
    Rui Cao\textsuperscript{\rm 1}\corresponding,
    Roy Ka-Wei Lee\textsuperscript{\rm 3}\corresponding
}
\affiliations{
    \textsuperscript{\rm 1}
    Singapore University of Technology and Design\\
    \textsuperscript{\rm 2}
    Nanyang Technological University\\
    \textsuperscript{\rm 3}
    The University of British Columbia\\
    \textsuperscript{\rm 4}
    University of Exeter\\
    YHU042@e.ntu.edu.sg, Z.Fu@exeter.ac.uk, rui\_cao@sutd.edu.sg, roy.lee@ubc.ca
}

\begin{document}

\maketitle

\begin{abstract}
Offensive evidence in videos is often sparse and distributed across visual content, speech, and on-screen text. Large vision-language models (VLMs) integrate these cues, but applying them to every segment is costly. Existing rationale distillation typically transfers a single explanation, entangling perception, background knowledge, and decision reasoning. We introduce \textsf{TIDE} (Temporal Intervention-Guided Disentangled Evidence Distillation), a framework for compact, segment-level offensive-video understanding. \textsf{TIDE} decomposes teacher supervision into perception, knowledge grounding, and joint reasoning, learned through distinct prompts and targets by one shared student VLM. Matched counterfactual objectives encourage each stage to respond to the removal of its supporting evidence or upstream traces. \textsf{TIDE} selects and weights teacher rationales by temporal IoU, label consistency, and evidence specificity, filtering out those below the quality threshold. Across three benchmarks and three compact VLM backbones, \textsf{TIDE} consistently improves over student zero-shot inference, label-only fine-tuning, and monolithic rationale distillation, with particularly strong gains in temporal localization.
\end{abstract}

\begin{links}
    \link{Code}{https://github.com/Social-AI-Studio/TIDE}
\end{links}

\section{Introduction}

\input{main/intro_edit}

\section{Related Work}

\input{main/related_work}

\section{Methodology}

\input{main/method_edit}

\section{Experiment Settings}
\input{main/experiment_edit}

\section{Experimental Results}

\input{main/results_edit}

\section{Conclusion}

\input{main/conclusion}

\section*{Acknowledgments}
This research is supported by the National Research Foundation, Prime Minister’s Office, Singapore, and the Ministry of Digital Development and Information, under its Online Trust and Safety (OTS) Research Programme (S24T2TS007). Any opinions, findings and conclusions or recommendations expressed in this material are those of the author(s) and do not reflect the views of National Research Foundation, Prime Minister’s Office, Singapore, the Ministry of Digital Development and Information, or the Centre for Advanced Technologies in Online Safety.

\section{Ethics Statement}
TIDE is intended to support human moderators by flagging potentially offensive segments and providing reviewable evidence, not to make autonomous removal decisions. The benchmark labels reflect particular annotation guidelines and do not constitute universal or platform-specific moderation policies. False positives may suppress legitimate speech, including quotation, counter-speech, or educational discussion; false negatives may leave harmful material unflagged. Teacher-generated rationales may reproduce stereotypes, contain inaccurate explanations, or amplify offensive language. Human oversight, policy-specific validation and subgroup evaluation are therefore necessary before deployment. Our current benchmark evaluation does not establish fairness or moderator usefulness. We use existing datasets and will distribute code, prompts, scored rationales and the deduplicated HateMM identifiers only in accordance with the applicable dataset licences, platform conditions, and privacy requirements; potentially harmful excerpts should be handled with appropriate access controls.

\bibliography{aaai2027}


\clearpage
\section{Appendix}
\input{main/app}

\end{document}

%% file: main/intro_edit.tex
Offensive video content can reinforce discrimination, harm targeted communities, and burden moderation \citep{matamoros2021racism,williams2020hate,gillespie2018custodians,gerrard2020behind}. Its meaning can arise from speech, visual symbols, on-screen text, or their interactions. Offensive evidence is often temporally sparse, with brief offensive intervals embedded in benign footage \citep{yang2025revealing,wang2025hateclipseg}. Video-level classification is insufficient when moderators need to identify when the evidence occurs and what supports a decision \citep{sun2026multihateloc}. We study binary classification and localization of segments, contiguous video intervals treated as classification units, using sampled frames, automatic speech recognition (ASR), and OCR or other visible text. Segment predictions are aggregated into video-level labels. Large vision-language models (VLMs) can integrate these cues, but per-segment inference incurs substantial latency and cost \citep{koushik2025towards,sun2026multihateloc,sun2026towards,lang2026leaf}. This motivates transferring their capabilities into compact student VLMs.

Existing distillation offers limited supervision for temporally grounded moderation. Label-only fine-tuning does not explicitly supervise evidence, whereas monolithic rationale distillation transfers an explanation as one autoregressive target \citep{feng2024keypoint,hsieh2023distilling}. LEAF introduces stage-wise understanding and explanation supervision \citep{lang2026leaf}, and counterfactual distillation uses perturbed examples \citep{feng2024teaching}. Offensive-video understanding requires identifying relevant multimodal cues, interpreting them through contextual knowledge, and connecting both to a decision \citep{feng2024keypoint,shridhar2023distilling}. Separating these learning targets may improve knowledge transfer. Temporal localization identifies when offensive content occurs \citep{wang2025hateclipseg,sun2026towards}, and Video-OPD uses annotated intervals to validate teachers for temporal video grounding \citep{pmlr-v306-li26im}. Our focus is on using temporal annotations to assess offline, label-conditioned explanations for offensive segments and aligning supervision with their distinct evidence dependencies.

We propose \textsf{TIDE}, a \textbf{T}emporal \textbf{I}ntervention-Guided \textbf{D}isentangled \textbf{E}vidence Distillation framework, which structures teacher rationales into \emph{perception} of observable evidence, \emph{knowledge grounding} for contextual interpretation, and \emph{joint reasoning} connecting both to a segment decision. The same compact student VLM learns three separate prompt-conditioned targets and the downstream stages receive upstream traces. Because teacher rationales can be vague or temporally misaligned, \textsf{TIDE} selects and weights them using training annotations, combining temporal Intersection over Union (tIoU), label consistency, and evidence specificity. Matched counterfactual objectives remove supporting evidence or upstream traces, encouraging corresponding output distributions to change. These objectives encourage evidence sensitivity rather than establish causal faithfulness.

We evaluate \textsf{TIDE} on HateClipSeg \citep{wang2025hateclipseg}, MultiHateClip \citep{wang2024multihateclip}, and HateMM \citep{das2023hatemm} with Qwen3-VL-2B, Qwen3-VL-4B, and Gemma-3-4B. Across nine settings, \textsf{TIDE} improves over monolithic rationale distillation by 9.1 Video-F1, 5.6 Segment-F1, and 12.8 tIoU@0.5 points on average.

Our contributions are threefold. (i) We introduce \textsf{TIDE}, a capability-separated, segment-level rationale distillation framework using a shared student. (ii) We combine temporally informed rationale selection, filtering, and weighting with matched counterfactual training. (iii) We demonstrate consistent gains from \textsf{TIDE} across three benchmarks and three backbones, especially in temporal localization, and report a deduplicated HateMM split to address duplicate leakage.

%% file: main/related_work.tex
\subsubsection{Multimodal Offensive Video Detection.} Multimodal offensive content can depend on cross-modal incongruity, implicit meaning, and cultural or linguistic context \citep{kiela2020hateful,lin2023beneath,bui2025multi3hate}. Videos add temporal context and sparse harmful cues. HateMM, MultiHateClip, ToxVidLM, and HateClipSeg provide complementary annotations for video-level classification, multilingual detection, toxicity, and temporal localization \citep{das2023hatemm,wang2024multihateclip,maity2024toxvidlm,wang2025hateclipseg}. Recent work improves multimodal fusion and temporal modeling \citep{koushik2025towards,cespedes2025mm,yue2025multimodal}, weakly supervised hate localization \citep{sun2026multihateloc}, and training-free localization \citep{sun2026towards}. \textsf{TIDE} complements these approaches through compact binary segment-level distillation using frames, ASR and visible text rather than raw video.

\subsubsection{Reasoning Distillation from Large Multimodal Models.} Chain-of-thought and step-by-step distillation transfer intermediate reasoning to smaller students \citep{wei2022chain,hsieh2023distilling}, including explanations for offensive memes \citep{lin2023beneath}. LEAF distills explanations and labels for lightweight video-level detection \citep{lang2026leaf}. RAMF and MARS use adversarial, hate-supporting or counter-perspective reasoning \citep{yang2025reasoning,yang2026training}. Broader video distillation uses pseudo-captions \citep{zhao2024distilling}, decomposed VideoQA traces \citep{shi2025enhancing}, label-rationalization self-training \citep{zohar2025video}, and multiple quality-aware teacher responses \citep{li2026beyond}. Motivated by knowledge-reasoning separation in HinD \citep{zhao2025hindsight}, \textsf{TIDE} learns separate capability-specific targets, with temporally assessed rationales and matched evidence or trace interventions for segment-level predictions.

\subsubsection{Temporal Evidence Grounding and Rationale Faithfulness.} 
Sparse harmful cues mean a correct video-level label does not guarantee localization of the relevant interval \citep{yang2025revealing}. Temporal grounding evaluates overlap with annotated intervals \citep{lan2023survey}. Video-OPD uses temporal annotations to validate teacher reliability and prioritize informative student trajectories in on-policy video grounding \citep{pmlr-v306-li26im}. In contrast, \textsf{TIDE} assesses offline, label-conditioned offensive-video rationales and uses the selected explanations for separate prompted stages. Natural-language rationales may not reflect a model's actual decision process \citep{turpin2023language,lanham2023measuring}. SCOTT and counterfactual distillation use modified rationales or inputs to improve reasoning behavior \citep{wang2023scott,feng2024teaching}. \textsf{TIDE} adapts matched evidence and upstream-trace interventions to multimodal segment reasoning, encouraging output sensitivity without guaranteeing causal faithfulness.

%% file: main/method_edit.tex
\begin{figure*}[!t]
    \centering    \includegraphics[width=\linewidth]{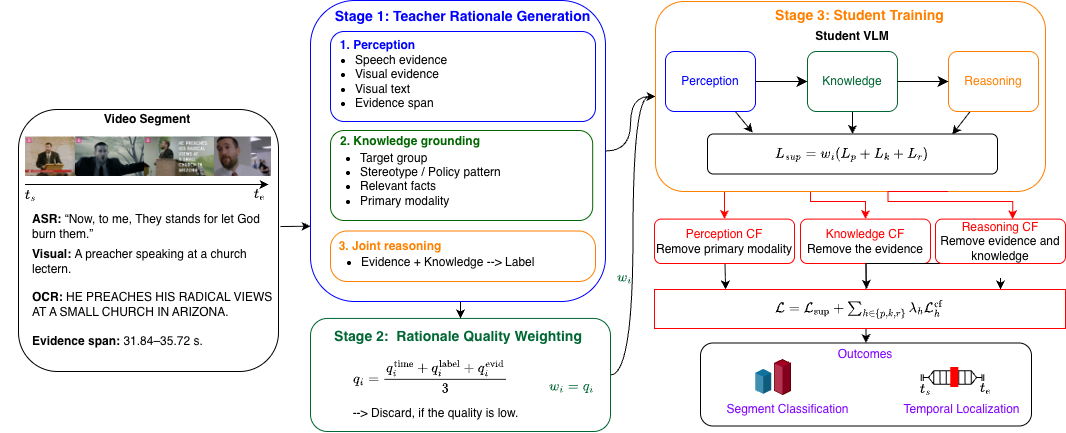}
    \caption{Overview of Temporal Intervention-Guided Disentangled Evidence Distillation (\textsf{TIDE}).
    After segment construction, a teacher generates a structured rationale containing perception, knowledge-grounding, and joint-reasoning fields \textbf{(Stage 1)}. The rationale is then evaluated using temporal alignment, label consistency, and evidence specificity; low-quality rationales are discarded and retained rationales are assigned quality weights
    \textbf{(Stage 2)}. Finally, A shared student VLM is trained with separate supervision targets and matched counterfactual objectives \textbf{(Stage 3)}.
    }
    \label{fig:overview}
\end{figure*}

\subsection{Framework Overview}

\textsf{TIDE} distills temporally grounded teacher rationales into a compact student VLM (Figure \ref{fig:overview}). First, a teacher generates structured explanations for annotated segments. Second, rationale quality assessment selects and weights supervision using temporal alignment, label consistency, and evidence specificity. Third, the student learns separate perception, knowledge-grounding, and joint-reasoning targets with matched counterfactual objectives. All three stages share the same VLM backbone and LoRA adapter. Disentanglement refers to separation of supervision targets and input dependencies.
At inference, the student is called sequentially; its generated perception trace informs knowledge grounding, and both traces inform joint reasoning, which predicts the segment label. No gold labels or teacher-generated traces are supplied at inference.

For each video $V$, we construct temporal segments $\{s_1,\ldots,s_K\}$. Segment $s_i$ has interval
\[
B_i=[t_i^{\mathrm{start}},t_i^{\mathrm{end}}]
\]
and multimodal input
\[
x_i=\{F_i,A_i,O_i\},
\]
where $F_i$ denotes sampled visual frames, $A_i$ denotes the ASR transcript, and $O_i$ denotes OCR or visible on-screen text when available. The framework does not directly process raw audio waveforms. The target is a binary segment label
\[
y_i\in\{\text{normal},\text{offensive}\}.
\]

\subsection{Segment construction}
\label{sec:method-segmentation}
Our framework operates uniformly on temporal
segments, although the benchmarks annotate
offensive content at different granularities.
We use the predefined segments in HateClipSeg
directly. For MultiHateClip and HateMM, we
construct segments using ASR sentence boundaries
and assign a positive label if a segment overlaps
any annotated offensive interval, and a negative
label otherwise. When ASR sentence timestamps
are unavailable, we use non-overlapping two-second
windows. The same segmentation procedure is used
across all compared settings.

\subsection{Stage 1: Disentangled Teacher Rationale Generation}
\label{sec:teacher_rationale}

Stage~1 constructs the structured supervision in Figure~\ref{fig:overview}.
For each annotated training segment \(s_i\), the teacher receives its multimodal inputs \(x_i\), temporal interval \(B_i\), and human-assigned label \(y_i\). Following label-conditioned rationalization \citep{hsieh2023distilling,zohar2025video}, we ask the teacher to explain the givenlabel rather than predict it independently. And the teacher generates explanations conditioned on human-assigned labels rather than independently determining the classification standard. This choice is motivated by the imperfect zero-shot GPT-5.4 results in Table \ref{tab:main-results}: conditioning avoids relying on independently predicted labels and is intended to reduce the need for label correction. It does not guarantee a correct explanation. We generate three candidate rationales at temperatures 0, 0.5 and 1.0, each separating observable perception, knowledge grounding and joint reasoning. Perception describes observable speech, visual content, visible text, a summary, and a cited evidence interval. Knowledge grounding supplies the contextual information needed to interpret the evidence, such as target groups and relevant social or policy knowledge. Joint reasoning connects the evidence and knowledge to the returned binary label. Candidate quality is assessed before distillation. The exact teacher and student prompts and target schemas are provided in the Appendix.

\subsection{Stage 2: IoU-Grounded Rationale Quality Weighting}
\label{sec:method-quality}
Stage~2 determines whether a teacher rationale is used for distillation and how strongly it contributes. For segment \(i\), the teacher produces three candidates \(r_{ij}\), \(j\in\{1,2,3\}\). A candidate is invalid if it cannot be parsed as JSON, lacks required fields, or is a refusal. Each valid candidate receives three quality scores.

\paragraph{Temporal alignment.}
For an offensive segment, the temporal score is the temporal IoU between the teacher-predicted evidence span $e_{ij}$ and annotated harmful span $g_{ij}$:
\[
q_{ij}^{\mathrm{time}}=\operatorname{tIoU}(e_{ij},g_{ij})=\frac{|e_{ij}\cap g_{ij}|}{|e_{ij}\cup g_{ij}|}.
\]
A missing evidence span for an offensive segment receives 0. For a normal segment, the gold harmful span is empty; we define $q_{ij}^{\mathrm{time}}=1$ when $e_{ij}$ is empty and $q_{ij}^{\mathrm{time}}=0$ otherwise.

\paragraph{Label consistency.}
The label consistency score checks whether the teacher's predicted label matches the ground-truth segment label:
\[
q_{ij}^{\mathrm{label}} = \mathbb{I}[\hat{y}_{ij}^{Teacher} = y_{i}],
\]
where $\hat{y}_{i}^{Teacher}$ is the teacher-predicted label.

\paragraph{Evidence specificity.}
The evidence-specificity score $q_{ij}^{\mathrm{evid}}$ checks whether the rationale provides concrete support. Let \(b_{ij}=1\) if at least one speech, visual, or on-screen-text field is nonempty, contains at least three characters, and is not a placeholder (e.g., \texttt{none or no evidence}; otherwise \(b_{ij}=0\). We set
\[q^{\mathrm{evid}}_{ij}=\begin{cases}b_{ij},&y_i=\mathrm{offensive},\\1-b_{ij},&y_i=\mathrm{normal}.\end{cases}\]

This binary score checks evidence presence consistent with the label.

The composite score and selected candidate are
\[q_{ij}=\frac{q^{\mathrm{time}}_{ij}+q^{\mathrm{label}}_{ij}+q^{\mathrm{evid}}_{ij}}{3},\qquad j_i^*=\arg\max_{j\in\mathcal V_i}q_{ij},\]

where \(\mathcal V_i\) is the set of valid candidates. We retain the selected rationale if \(\mathcal V_i\ne\emptyset\) and \(q_{ij_i^*}\geq 0.3\), assigning weight \(w_i=q_{ij_i^*}\). Otherwise the segment is excluded from rationale distillation. Fewer than 0.9\% of segments are excluded on each dataset, indicating that quality assessment primarily serves candidate selection and weighting. Detailed exclusion statistics and quality analysis are provided in the Appendix.

\subsection{Stage 3: Disentangled Supervised Distillation}
\label{sec:method-disentangled}
Stage~3 trains the compact student using the retained teacher rationale and its counterfactual variants. 
Unlike monolithic distillation, TIDE converts a retained teacher rationale into three separately tokenized JSON targets \(z_i^p\), \(z_i^k\), and \(z_i^r\), for perception, knowledge grounding, and joint reasoning. Each has a distinct system prompt and input context, while all stages share one VLM and one LoRA adapter. Perception receives the segment inputs; knowledge grounding receives the perception trace and its text context; joint reasoning receives the segment inputs and both upstream traces. Training uses teacher-derived traces as stage inputs, whereas inference uses the student's generated traces. The final stage supplies the binary segment label.

Let \(c_i^h\) denote the prompt and inputs of stage \(h\in\{p,k,r\}\) and \(T_i^h\) the number of supervised response tokens. The response-level loss is

\[\mathcal L_{i,h}^{\mathrm{sup}}=-\frac{1}{T_i^h}\sum_{t=1}^{T_i^h}\log p_\theta(z^h_{i,t}\mid c_i^h,z^h_{i,<t}).\]

The rationale quality weight \(w_i\) scales the supervised contribution of each stage.

\subsection{Counterfactual Evidence Interventions}
\label{sec:method-cf}

For each student stage \(h\), we construct a perturbed context \(\tilde c_i^h\) by removing information intended to support its target. The perception intervention removes observable visual and speech inputs; the knowledge intervention removes the supplied perception trace; the joint-reasoning intervention removes both upstream traces while retaining the segment input. These interventions test sensitivity to the specified input changes, not necessarily to all available evidence.

Using the same response target and response-token positions, let \(P_{i,h,t}=p_\theta(\cdot\mid c_i^h,z_{i,<t}^h)\) and \(\tilde P_{i,h,t}=p_\theta(\cdot\mid\tilde c_i^h,z_{i,<t}^h)\). The stage-level KL divergence and margin loss are

\[D_{i,h}=\frac{1}{T_i^h}\sum_{t=1}^{T_i^h}D_{\mathrm{KL}}(P_{i,h,t}\parallel\tilde P_{i,h,t}),\] \[\mathcal L^{\mathrm{cf}}_{i,h}=\max(0,m-D_{i,h}).\]

We apply the counterfactual term to offensive training examples for which the required perturbed context is available. Normal examples receive supervised distillation only. The combined objective uses quality-weighted supervision and stage-specific intervention losses:

\[\mathcal L=\mathcal L_{\mathrm{sup}}+\sum_{h\in\{p,k,r\}}\lambda_h\mathcal L^{\mathrm{cf}}_h\]

Here \(\lambda_h\) controls the contribution of each counterfactual loss, and each \(\mathcal L^{\mathrm{cf}}_h\) is averaged over its eligible offensive examples. The objective encourages the output distribution to respond to removed information, but a large KL alone does not establish meaningful evidence use or causal rationale faithfulness.

%% file: main/experiment_edit.tex
\subsubsection{Datasets.}

We evaluate \textsf{TIDE} on three offensive-video
benchmarks with different annotation taxonomies, harmonized into a shared binary label space for
initial moderation screening.
HateClipSeg~\citep{wang2025hateclipseg} provides five offensive categories (\textit{Hateful, Insulting, Sexual, Violent, and Self-Harm}), which are mapped to the offensive positive class, with \textit{Normal} as the non-offensive negative class. For the English subset of MultiHateClip~\citep{wang2024multihateclip}, we merge \textit{hateful} and \textit{offensive} into the offensive class. For HateMM~\citep{das2023hatemm}, \textit{hate} and \textit{non-hate} are mapped to offensive and non-offensive labels, respectively.

While offensive-language research defines
offensiveness in terms of unacceptable expressions
and targeted offenses~\citep{zampieri2019offenseval},
our broader operational definition follows the
human-annotated categories of each video benchmark.
This harmonization supports cross-dataset
evaluation rather than category-specific
moderation decisions.

We use the official splits for HateClipSeg and
MultiHateClip and reconstruct the HateMM splits
to address duplicate leakage. All compared methods use the same dataset partitions, with segment construction described
in Section~\ref{sec:method-segmentation}Segment construction.

Dataset statistics is provided in the Appendix Dataset Statistics.
In addition, because the original HateMM partitions contain duplicate videos, all HateMM experiments use a deduplicated split. The duplicate-detection and split-reconstruction procedures are provided in the Appendix Duplicate Leakage in HateMM.

\subsubsection{Baselines and Compared Settings.}
All settings use the same backbone, input schema, and segment construction; all trained settings share the same LoRA configuration and training budget. They differ only in supervision: (1)~\emph{Student Model Zero-shot}: the instruction-tuned backbone prompted with our schema; (2)~\emph{Large Model zero-shot}: GPT-5.4 under label-free zero-shot inference as a large-model reference; (3)~\emph{SFT (label only)}: fine-tuning on segment labels without rationales; (4)~\emph{Monolithic rationale distillation}: which applies a single NLL to the same selected full teacher rationales used by TIDE;(5)~\emph{\textsf{TIDE} w/o CF}: separated perception, knowledge-grounding, and reasoning losses without counterfactual losses; and (6)~\emph{\textsf{TIDE} (ours)}: capability-separated supervision with matched counterfactual evidence-intervention losses. 
For video-level results, we also compare with \emph{LEAF}~\cite{lang2026leaf}, the strongest published lightweight offensive-video system, retrained with its official code and original teacher configuration on splits identical to ours. Although LEAF also distills explanations and labels, we report it separately from our controlled monolithic baseline because it uses a different 2-stage training procedure and does not produce segment-level predictions. We therefore compare LEAF only
on Video-F1.

The Appendix further reports comparisons with additional larger-capacity VLM baselines under the same evaluation protocol.

\subsubsection{Metrics.}
We report macro-F1 at the video level (Video-F1) and segment level (Segment-F1). For temporal localization, we compute temporal Intersection over Union (tIoU) between predicted and ground-truth offensive intervals and report thresholds of $0.1$, $0.3$, and $0.5$.

\begin{table*}[t]
\centering
\small
\setlength{\tabcolsep}{2.8pt}
\renewcommand{\arraystretch}{1.03}
\begin{tabular*}{\textwidth}{
@{\extracolsep{\fill}}
ll
ccc@{\hspace{8pt}}
ccc@{\hspace{8pt}}
ccc
@{}
}
\toprule
\multirow{2}{*}{Models}
& \multirow{2}{*}{Setting}
& \multicolumn{3}{c}{\textbf{HCS}}
& \multicolumn{3}{c}{\textbf{MHC}}
& \multicolumn{3}{c}{\textbf{HateMM-Dedup}} \\
\cmidrule(lr){3-5}
\cmidrule(lr){6-8}
\cmidrule(lr){9-11}
&
& Video-F1 & Segment-F1 & tIoU@.5
& Video-F1 & Segment-F1 & tIoU@.5
& Video-F1 & Segment-F1 & tIoU@.5 \\

\midrule
GPT-5.4
& Zero-shot 
& 0.707 & 0.627 & 0.209
& 0.681 & 0.626 & 0.202
& 0.732 & 0.612 & 0.305 \\

\midrule
\multirow{6}{*}{Qwen3-VL-2B}
& Zero-shot
& 0.594 & 0.576 & 0.159
& 0.596 & 0.536 & 0.125
& 0.349 & 0.319 & 0.125 \\

& Label SFT
& 0.641 & 0.602 & 0.187
& 0.620 & 0.584 & 0.193
& 0.623 & 0.483 & 0.154 \\

& Mono. Distill.
& 0.656 & 0.607 & 0.201
& 0.642 & 0.604 & 0.190
& 0.659 & 0.522 & 0.175 \\

& LEAF$^{\dagger}$
& 0.624 & -- & --
& 0.668 & -- & --
& 0.737 & -- & -- \\

& \textsf{TIDE} w/o CF
& 0.707 & 0.635 & 0.212
& 0.674 & 0.625 & 0.204
& 0.689 & 0.590 & 0.221 \\

& \textsf{TIDE}
& \textbf{0.772} & \textbf{0.645} & \textbf{0.258}
& \textbf{0.704} & \textbf{0.636} & \textbf{0.235}
& \textbf{0.754} & \textbf{0.603} & \textbf{0.303} \\

\midrule

\multirow{6}{*}{Qwen3-VL-4B}
& Zero-shot
& 0.612 & 0.592 & 0.204
& 0.612 & 0.554 & 0.171
& 0.642 & 0.535 & 0.221 \\

& Label SFT
& 0.702 & 0.619 & 0.194
& 0.653 & 0.609 & 0.185
& 0.653 & 0.540 & 0.252 \\

& Mono. Distill.
& 0.725 & 0.625 & 0.211
& 0.667 & 0.612 & 0.182
& 0.665 & 0.558 & 0.252 \\

& LEAF$^{\dagger}$
& 0.702 & -- & --
& 0.709 & -- & --
& 0.773 & -- & -- \\

& \textsf{TIDE} w/o CF
& 0.756 & 0.647 & 0.216
& 0.698 & 0.626 & 0.239
& 0.714 & 0.591 & 0.351 \\

& \textsf{TIDE}
& \textbf{0.774} & \textbf{0.654} & \textbf{0.276}
& \textbf{0.738} & \textbf{0.660} & \textbf{0.263}
& \textbf{0.782} & \textbf{0.623} & \textbf{0.441} \\

\midrule

\multirow{6}{*}{Gemma-3-4B}
& Zero-shot
& 0.529 & 0.524 & 0.148
& 0.549 & 0.498 & 0.106
& 0.523 & 0.476 & 0.164 \\

& Label SFT
& 0.607 & 0.547 & 0.183
& 0.588 & 0.590 & 0.185
& 0.643 & 0.551 & 0.211 \\

& Mono. Distill.
& 0.648 & 0.591 & 0.210
& 0.634 & 0.601 & 0.189
& 0.680 & 0.554 & 0.212 \\

& LEAF$^{\dagger}$
& 0.740 & -- & --
& 0.711 & -- & --
& 0.768 & -- & -- \\

& \textsf{TIDE} w/o CF
& 0.740 & 0.619 & 0.483
& 0.687 & 0.625 & 0.270
& 0.710 & 0.589 & 0.289 \\

& \textsf{TIDE}
& \textbf{0.770} & \textbf{0.688} & \textbf{0.489}
& \textbf{0.735} & \textbf{0.657} & \textbf{0.316}
& \textbf{0.770} & \textbf{0.608} & \textbf{0.390} \\

\bottomrule
\end{tabular*}
\caption{
Main results on HateClipSeg (HCS), MultiHateClip (MHC), and HateMM-Dedup. We report tIoU@0.5 as the primary strict temporal-localization metric. Complete results at all tIoU thresholds are provided in Appendix, and standard deviations and statistical
significance tests are reported in
Appendix. GPT-5.4 is evaluated under label-free zero-shot inference and serves as a large-model reference.
\textbf{Bold} denotes the best result within each backbone and dataset. $^{\dagger}$LEAF is a video-level-only baseline; segment-level and temporal-localization metrics are not reported.
}
\label{tab:main-results}
\end{table*}

\subsection{Implementation Details}
\label{sec:exp-impl}

\subsubsection{Adaptive frame sampling.}
For each video segment, we uniformly sample frames by duration: 2 frames for segments shorter than 2 seconds, 3 for 2--10 seconds, 5 for 10--30 seconds, and 7 for segments longer than 30 seconds. The same policy is used for teacher rationale generation, student training, inference, and HateMM duplicate hashing.

\subsubsection{Teacher.}
\label{sec:exp-teacher}
We use \texttt{openai/gpt-5.4} as the teacher for all reported rationales. For each segment, we generate three candidates at temperatures $0$, $0.5$, and $1.0$, with maximum length 1024 tokens. Each candidate is parsed as JSON and checked for required fields; invalid candidates are discarded. Among valid candidates, we select the highest-scoring rationale, and segments with no valid candidate are excluded from rationale-distillation training. ASR is produced by Whisper large-v3 with per-video caching.

\subsubsection{Students.}
We use Qwen3-VL-2B, Qwen3-VL-4B, and Gemma-3-4B, each with one LoRA adapter ($r{=}64$, $\alpha{=}128$, dropout $0.05$). Training uses learning rate $2\times10^{-5}$, 3 epochs, batch size 3 with gradient accumulation 4, 5\% linear warmup, gradient clipping at $1.0$, and 2048-token sequence truncation. Loss components are weighted equally where applicable, and the counterfactual margin is $m=0.2$. Inference uses greedy decoding. All experiments run on a single NVIDIA A40 GPU, are repeated \textbf{three} times, and are reported as \textbf{averages}.

%% file: main/results_edit.tex
\subsection{Main Results}
\label{sec:results-main}

Table~\ref{tab:main-results} presents Video-F1,
Segment-F1, and tIoU@0.5 on HateClipSeg,
MultiHateClip, and HateMM-Dedup.
Complete temporal-localization results and
statistical analysis are provided in
Appendix.

We examine whether teacher rationales outperform label-only supervision, structured temporal supervision improves on monolithic explanation imitation, and matched counterfactual interventions enhance evidence sensitivity.

\paragraph{Rationale text improves recognition more than localization.}
Across all datasets and backbones, Video-F1 and Segment-F1 improve monotonically from label-only SFT to monolithic rationale distillation, \textsf{TIDE} w/o CF, and full \textsf{TIDE}. However, monolithic distillation provides limited localization gains. For example, on HateMM-Dedup, Gemma-3-4B improves from 0.643 to 0.680 in Video-F1, but only from 0.211 to 0.212 in tIoU@0.5. 
On MultiHateClip, Qwen3-VL-4B improves Video-F1 from 0.653 to 0.667, while tIoU@0.5 decreases from 0.185 to 0.182.  This gap indicates that teacher explanations provide useful semantic signal for recognizing offensive content, but a single free-form rationale is a weak supervisory channel for learning where the harmful evidence occurs in time.

\paragraph{Capability-separated supervision yields the largest temporal gains.}

Compared with monolithic distillation, \textsf{TIDE} w/o CF uses the same teacher rationales but separates perception, knowledge 
grounding, and joint reasoning into distinct supervision targets. 
It improves all three metrics across the nine dataset-backbone settings. The localization gains are particularly pronounced for Gemma-3-4B on HateClipSeg, where tIoU@0.5 increases from 0.210 to 0.483, and for Qwen3-VL-4B on HateMM-Dedup, from 0.252 to 0.351. 
These results support capability-separated supervision for learning temporally grounded segment predictions. And the larger temporal gains show that \textsf{TIDE} provides targeted segment-level supervision rather than merely richer explanation imitation.

\paragraph{Counterfactual interventions further improve evidence sensitivity.}

Full \textsf{TIDE} consistently outperforms \textsf{TIDE} w/o CF across all nine settings. 
For Qwen3-VL-4B on HateMM-Dedup, Video-F1 increases from 0.714 to 0.782, Segment-F1 from 0.591 to 0.623, and tIoU@0.5 from 0.351 to 0.441. 
The localization improvement is smaller for Gemma-3-4B on HateClipSeg, from 0.483 to 0.489. 
These gains suggest that matched interventions improve evidence sensitivity by encouraging the corresponding output distributions to change when their supporting inputs or upstream rationale traces are removed.

\paragraph{Compact students compare favorably with GPT-5.4.}
Despite using 2B-4B backbones, full \textsf{TIDE} outperforms label-free zero-shot GPT-5.4 on Video-F1 in all 9 settings, Segment-F1 in 7 settings, and tIoU@0.5 in 8 settings.
The only strict-localization exception is Qwen3-VL-2B on HateMM-Dedup, where the results are 0.303 and 0.305, respectively.
This shows that offline teacher supervision can produce compact, task-specific students that outperform direct large-model inference in most settings.

\paragraph{Stability across runs.}
\textsf{TIDE} exhibits low variation across three
runs, with sample standard deviations ranging
from 0.004 to 0.012. Compared with the stronger applicable baseline, 24 of 27 improvements are nominally significant, with 14 remaining significant after Holm correction. Detailed statistics are provided in Appendix.

\begin{table}[t]
\centering
\small
\setlength{\tabcolsep}{3.0pt}
\renewcommand{\arraystretch}{1.05}
\begin{tabular}{@{}llrrr@{}}
\toprule
Model & Stage & ZS Err. & Corrected & Rate (\%) \\
\midrule
\multirow{4}{*}{Qwen3-VL-2B}
& Format     &   1 &   1 & 100.0 \\
& Perception & 587 & 263 &  44.8 \\
& Knowledge  & 280 & 130 &  46.4 \\
& Reasoning  &  58 &  30 &  51.7 \\
\midrule
\multirow{4}{*}{Qwen3-VL-4B}
& Format     &  14 &   9 &  64.3 \\
& Perception & 479 & 237 &  49.5 \\
& Knowledge  & 300 & 125 &  41.7 \\
& Reasoning  & 105 &  51 &  48.6 \\
\midrule
\multirow{4}{*}{Gemma-3-4B}
& Format     &   6 &   6 & 100.0 \\
& Perception & 602 & 355 &  59.0 \\
& Knowledge  & 324 & 196 &  60.5 \\
& Reasoning  &  95 &  61 &  64.2 \\
\bottomrule
\end{tabular}
\caption{Paired correction of zero-shot failure modes by \textsf{TIDE} on HateClipSeg. Each zero-shot error is assigned to its earliest failed stage. \emph{ZS Err.} denotes the number of zero-shot errors in each category; \emph{Corrected} denotes the number of these errors predicted correctly after \textsf{TIDE} training.}
\label{tab:hcs_failure_correction}
\end{table}

\subsection{Disentanglement and Counterfactual Intervention Improve Temporal Grounding}
\label{sec:results-why}
The progression from monolithic distillation to \textsf{TIDE} w/o CF and full \textsf{TIDE} supports the two main design choices. Capability-separated losses provide direct supervision for evidence extraction, knowledge grounding, and final reasoning, while counterfactual interventions encourage each component to respond when its supporting input or upstream rationale trace is removed. Their complementary gains are most pronounced on temporal localization, suggesting better alignment between positive segment predictions and offensive evidence.



\subsection{Comparison with LEAF}
\label{sec:results-leaf}

We retrain LEAF on the same splits and compare only Video-F1, as it does not support segment detection or temporal localization.\footnote{Our LEAF results on HateMM may differ from those reported in the original paper because we retrain the method using the de-duplicate splits.}
\textsf{TIDE} matches or outperforms LEAF in all comparable settings. For Qwen3-VL-2B, Video-F1 increases from 0.624 to 0.772 on HateClipSeg and from 0.668 to 0.704 on MultiHateClip. On HateMM-Dedup, where LEAF is particularly competitive, \textsf{TIDE} achieves smaller gains, with Qwen3-VL-4B improving from 0.773 to 0.782 and Gemma-3-4B from 0.768 to 0.770. 
Thus, \textsf{TIDE} preserves or improves video-level performance while additionally producing structured segment predictions and temporally localized evidence.

\subsection{Failure-mode Analysis}
\label{sec:results-failure}

We conduct a paired failure analysis on HateClipSeg, which supports segment-level temporal evaluation. For each zero-shot segment error, GPT-5.4 receives the sampled frames, overlapping ASR transcript, gold label, and model output, and assigns the error to the earliest failed stage: perception, knowledge grounding, or joint reasoning. We then test whether \textsf{TIDE} corrects the same segment, revealing whether improvements occur at the stages it explicitly supervises. As shown in Table~\ref{tab:hcs_failure_correction}, \textsf{TIDE} corrects 855 of 1,668 perception failures (51.3\%), 451 of 904 knowledge-grounding failures (49.9\%), and 142 of 258 joint-reasoning failures (55.0\%) across backbones. Excluding format failures and unresolved cases, \textsf{TIDE} improves multiple targeted capabilities rather than merely calibrating final labels.

\subsection{Efficiency}
\label{sec:results-efficiency}

\begin{figure}[t]
    \centering
    \includegraphics[
        width=\columnwidth
    ]{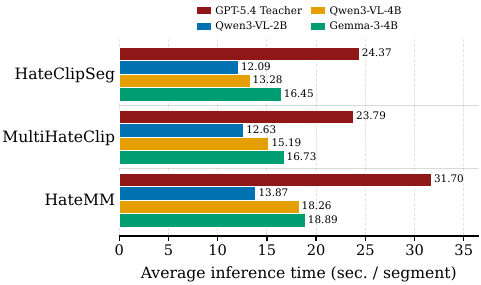}
    \caption{
    Average inference time per segment across the three datasets.
    Lower values indicate faster inference.
    }
    \label{fig:inference-time}
\end{figure}

Figure~\ref{fig:inference-time} shows that \textsf{TIDE}-trained students are 1.42$\times$--2.29$\times$ faster per segment than GPT-5.4 and require no recurring teacher API calls at deployment. 
Together with the gains in Table~\ref{tab:main-results}, these results show that \textsf{TIDE} transfers expensive teacher supervision into compact 2B--4B students that retain strong segment-classification and temporal localization performance at lower inference cost.

\section{Ablation Study}
\label{sec:ablation}

We conduct two ablation studies using Qwen3-VL-2B 
on HateClipSeg to examine the contribution of 
capability-separated supervision.
Both studies use the same teacher rationales, 
quality weights, and training budget, with results 
reported in Table~\ref{tab:ablation}.

\begin{table}[t]
\centering
\small
\setlength{\tabcolsep}{4pt}
\renewcommand{\arraystretch}{1.05}
\begin{tabular*}{\columnwidth}{
@{\extracolsep{\fill}}lccc@{}
}
\toprule
Setting & V-F1 & S-F1 & tIoU@.5 \\
\midrule

\multicolumn{4}{@{}l}{
\textit{Stage separation and field balancing}} \\[1pt]

Global NLL
& 0.656 & 0.607 & 0.201 \\

Field-balanced NLL
& 0.663 & 0.616 & 0.209 \\

\textsf{TIDE} w/o CF
& 0.707 & 0.635 & 0.212 \\

\textsf{TIDE}
& \textbf{0.772}
& \textbf{0.645}
& \textbf{0.258} \\

\midrule

\multicolumn{4}{@{}l}{
\textit{Capability subsets}} \\[1pt]

P
& 0.699 & 0.592 & 0.194 \\

K
& 0.675 & 0.581 & 0.183 \\

J
& 0.610 & 0.553 & 0.166 \\

P+K
& 0.690 & 0.622 & 0.211 \\

P+J
& 0.681 & 0.611 & 0.207 \\

K+J
& 0.659 & 0.610 & 0.196 \\

\textsf{TIDE}
& \textbf{0.772}
& \textbf{0.645}
& \textbf{0.258} \\

\bottomrule
\end{tabular*}
\caption{
Ablation studies using Qwen3-VL-2B on HateClipSeg.
The upper panel examines field balancing, stage
separation, and counterfactual training.
The lower panel evaluates different subsets of
perception (P), knowledge grounding (K), and
joint reasoning (J). \textbf{Bold} denotes the best result within each panel.
}
\label{tab:ablation}
\end{table}

\subsection{Stage separation versus field-level loss balancing}

One possible explanation for \textsf{TIDE}'s improvements is that normalizing the loss of each rationale component prevents longer fields from dominating shorter ones during training.
To distinguish this effect from stage separation,
we compare four settings:
\textit{Global NLL}, which computes the mean token loss over the complete rationale;
\textit{Field-balanced NLL}, which independently normalizes the loss of each rationale component within a single autoregressive output;
\textsf{TIDE} w/o CF and full \textsf{TIDE}.

Field balancing yields modest gains, increasing Video-F1 from 0.656 to 0.663 and tIoU@0.5 from 0.201 to 0.209. In contrast, \textsf{TIDE} w/o CF achieves 0.707 Video-F1 and 0.635 Segment-F1, while full \textsf{TIDE} further improves tIoU@0.5 to 0.258. 
These results indicate that field-level loss balancing alone cannot account for \textsf{TIDE}'s improvements and support the complementary roles of stage-separated
supervision and counterfactual training.

\subsection{Contribution of individual capabilities}

We further investigate whether all three capabilities are necessary by training students with different subsets of perception (P), knowledge grounding (K), and joint reasoning (J).
We evaluate all seven nonempty subsets, retaining only the supervision and corresponding intervention objectives of the selected stages.

Perception performs best among single-stage variants, while P+K achieves the strongest two-stage performance, improving Segment-F1 from 0.592 (P-only) to 0.622.Full \textsf{TIDE} further improves Segment-F1 to 0.645 and tIoU@0.5 from 0.211 to 0.258.
Removing any of the three stages reduces performance across all metrics, supporting their complementar roles in the proposed framework. These findings demonstrate the benefits of capability-separated training, rather than establishing independence among the model's internal capabilities.

%% file: main/conclusion.tex
Offensive-video moderation requires segment-level temporal understanding beyond video-level classification. We introduced \textsf{TIDE}, which trains compact students through separate objectives for perception, knowledge grounding, and joint reasoning, combined with matched counterfactual interventions and quality-weighted teacher rationales.

Across three datasets and three compact VLM backbones, \textsf{TIDE} consistently outperforms label-only fine-tuning and monolithic rationale distillation on video-, segment-, and temporal-localization metrics. We also identify duplicate leakage in HateMM and report results on a deduplicated split. Overall, \textsf{TIDE} offers an efficient approach to temporally grounded offensive-video moderation.

Our evaluation neverless has two limitations. First, we map dataset labels to binary classes, excluding fine-grained offensive categories. Second, we evaluate only three English-language benchmarks, so generalization across languages, cultures, and moderation policies remains untested. Future work will extend \textsf{TIDE} to fine-grained categorization and broader multilingual and cross-domain settings.

%% file: main/app.tex
\subsection{Dataset Statistics}
Table~\ref{tab:dataset_stats} summarizes the number of videos and constructed segments in each data split.

\begin{table}[!t]
\centering
\small\resizebox{\linewidth}{!}{
\begin{tabular}{llrrrrr}
\toprule
Dataset & Split & Videos & Segments & Pos. Seg. & Neg. Seg.  \\
\midrule
\multirow{3}{*}{HateClipSeg}
 & Train & 304 & 8,335 & 3,670 & 4,665 \\
 & Val & 44 & 1,119 & 517 & 602 \\
 & Test & 87 & 2,260 & 1,036 & 1,224 \\
\midrule
\multirow{3}{*}{MultiHateClip}
 & Train & 701 & 4,303 & 1,070 & 3,233 \\
 & Val & 100 & 628 & 243 & 385 \\
 & Test & 200 & 1,277 & 378 & 899 \\
\midrule
\multirow{3}{*}{HateMM}
 & Train & 718 & 18,367 & 5,389 & 12,978 \\
 & Val & 101 & 2,170 & 696 & 1,474 \\
 & Test & 200 & 5,182 & 1,686 & 3,496 \\
\bottomrule
\end{tabular}
}
\caption{Dataset statistics.}
\label{tab:dataset_stats}
\end{table}

\subsection{Complete Temporal-Localization Results}
\label{app:full-temporal-results}

Table~\ref{tab:full-temporal-results} reports the complete temporal
localization results at tIoU thresholds 0.1, 0.3, and 0.5. The main
paper reports tIoU@.5 to provide a compact comparison under the
strictest overlap criterion. The results at the more permissive
thresholds show the same overall pattern.

\begin{table*}[!t]
\centering

{\small
\setlength{\tabcolsep}{3.0pt}
\renewcommand{\arraystretch}{1.03}

\begin{tabular*}{\textwidth}{
@{\extracolsep{\fill}}
ll
ccc@{\hspace{8pt}}
ccc@{\hspace{8pt}}
ccc
@{}
}
\toprule
\multirow{2}{*}{Student}
& \multirow{2}{*}{Setting}
& \multicolumn{3}{c}{\textbf{HCS}}
& \multicolumn{3}{c}{\textbf{MHC}}
& \multicolumn{3}{c}{\textbf{HateMM}} \\
\cmidrule(lr){3-5}
\cmidrule(lr){6-8}
\cmidrule(lr){9-11}
&
& tIoU@.1 & tIoU@.3 & tIoU@.5
& tIoU@.1 & tIoU@.3 & tIoU@.5
& tIoU@.1 & tIoU@.3 & tIoU@.5 \\
\midrule
GPT-5.4
& Zero-shot w/o label
& 0.669 & 0.403 & 0.209
& 0.466 & 0.389 & 0.202
& 0.495 & 0.360 & 0.305 \\
\midrule

\multirow{6}{*}{Qwen-2B}
& Zero-shot
& 0.542 & 0.311 & 0.159
& 0.282 & 0.232 & 0.125
& 0.286 & 0.179 & 0.125 \\

& Label SFT
& 0.586 & 0.318 & 0.187
& 0.419 & 0.305 & 0.193
& 0.333 & 0.231 & 0.154 \\

& Mono. Distill.
& 0.602 & 0.363 & 0.201
& 0.432 & 0.310 & 0.190
& 0.344 & 0.244 & 0.175 \\

& LEAF
& -- & -- & --
& -- & -- & --
& -- & -- & -- \\

& TIDE w/o CF
& 0.621 & 0.387 & 0.212
& 0.434 & 0.338 & 0.204
& 0.372 & 0.267 & 0.221 \\

& TIDE
& \textbf{0.724} & \textbf{0.447} & \textbf{0.258}
& \textbf{0.463} & \textbf{0.354} & \textbf{0.235}
& \textbf{0.505} & \textbf{0.344} & \textbf{0.303} \\

\midrule

\multirow{6}{*}{Qwen-4B}
& Zero-shot
& 0.575 & 0.346 & 0.204
& 0.392 & 0.279 & 0.171
& 0.384 & 0.267 & 0.221 \\

& Label SFT
& 0.602 & 0.346 & 0.194
& 0.445 & 0.284 & 0.185
& 0.410 & 0.279 & 0.252 \\

& Mono. Distill.
& 0.617 & 0.400 & 0.211
& 0.475 & 0.266 & 0.182
& 0.432 & 0.333 & 0.252 \\

& LEAF
& -- & -- & --
& -- & -- & --
& -- & -- & -- \\

& TIDE w/o CF
& 0.671 & 0.410 & 0.216
& 0.477 & 0.342 & 0.239
& 0.481 & 0.389 & 0.351 \\

& TIDE
& \textbf{0.816} & \textbf{0.526} & \textbf{0.276}
& \textbf{0.499} & \textbf{0.363} & \textbf{0.263}
& \textbf{0.583} & \textbf{0.543} & \textbf{0.441} \\

\midrule

\multirow{6}{*}{Gemma-4B}
& Zero-shot
& 0.397 & 0.270 & 0.148
& 0.248 & 0.142 & 0.106
& 0.295 & 0.192 & 0.164 \\

& Label SFT
& 0.515 & 0.294 & 0.183
& 0.435 & 0.309 & 0.185
& 0.435 & 0.301 & 0.211 \\

& Mono. Distill.
& 0.532 & 0.351 & 0.210
& 0.436 & 0.311 & 0.189
& 0.441 & 0.311 & 0.212 \\

& LEAF
& -- & -- & --
& -- & -- & --
& -- & -- & -- \\

& TIDE w/o CF
& 0.588 & 0.538 & 0.483
& 0.492 & 0.353 & 0.270
& 0.516 & 0.438 & 0.289 \\

& TIDE
& \textbf{0.629} & \textbf{0.559} & \textbf{0.489}
& \textbf{0.514} & \textbf{0.396} & \textbf{0.316}
& \textbf{0.549} & \textbf{0.479} & \textbf{0.390} \\

\bottomrule
\end{tabular*}
}

\caption{ Complete temporal-localization results at tIoU thresholds 0.1, 0.3, and 0.5. HCS and MHC denote HateClipSeg and MultiHateClip,
respectively. The main paper reports tIoU@.5 for compactness.
Bold denotes the best result within each backbone and dataset.
}
\label{tab:full-temporal-results}
\end{table*}

\subsubsection{Duplicate Leakage in HateMM.}
We found duplicate videos across the original HateMM train and test partitions. Using the adaptive frame sampler in Section~\ref{sec:exp-impl} on full videos, we compute a 64-bit DCT-based perceptual hash for each grayscale resized sampled frame and link videos whose aligned hash sequences match exactly, i.e., maximum Hamming distance $0$. Union-find gives 29 duplicate groups covering 84 videos. For each group, we keep the copy with the most successfully decoded sampled frames, breaking ties by lexicographic video identifier, and remove the rest. We then rebuild train, validation, and test partitions from the remaining videos by label-stratified stable SHA-256 ordering, preserving the original split proportions. All HateMM methods use these same deduplicated partitions.

To quantify the effect of duplicate leakage, we retrain LEAF on both the original and deduplicated splits. Video-F1 decreases from 0.795, 0.823, and 0.806 to 0.737, 0.773, and 0.768 for Qwen3-VL-2B, Qwen3-VL-4B, and Gemma-3-4B, respectively. All main-paper HateMM results use the deduplicated split.

\subsection{Additional Experiments For Model-Scale Comparisons}
\label{app:model-scale-comparisons}

\paragraph{Motivation and setup.}
To examine whether the gains of \textsf{TIDE} can be explained by model capacity alone, we additionally evaluate larger VLMs under zero-shot, label-only SFT, and monolithic rationale distillation, with results reported
in Table~\ref{tab:model-scale-comparisons}. All settings use the same segment construction, multimodal inputs, binary label mapping, data splits, and evaluation protocol as the main experiments\footnote{We will release all data and code upon publication.}. Label SFT predicts only the segment label, whereas monolithic distillation applies a single NLL to the complete teacher rationale without capability-separated or counterfactual objectives. We report these comparisons on HateClipSeg and MultiHateClip. 

\begin{table*}[!t]
\centering
\small
\setlength{\tabcolsep}{3.2pt}
\renewcommand{\arraystretch}{1.05}
\resizebox{\textwidth}{!}{
\begin{tabular}{llcccccccccc}
\toprule
\multirow{2}{*}{\textbf{Model}}
& \multirow{2}{*}{\textbf{Setting}}
& \multicolumn{5}{c}{\textbf{HateClipSeg}}
& \multicolumn{5}{c}{\textbf{MultiHateClip}} \\
\cmidrule(lr){3-7}\cmidrule(lr){8-12}
& & Video-F1 & Segment-F1 & tIoU@0.1 & tIoU@0.3 & tIoU@0.5
  & Video-F1 & Segment-F1 & tIoU@0.1 & tIoU@0.3 & tIoU@0.5 \\
\midrule
\multirow{3}{*}{Qwen3-VL-8B}
& Zero-shot    & 0.641 & 0.615 & 0.642 & 0.384 & 0.214
               & 0.627 & 0.578 & 0.411 & 0.299 & 0.190 \\
& Label SFT    & 0.690 & 0.655 & 0.690 & 0.413 & 0.219
               & 0.661 & 0.623 & 0.469 & 0.314 & 0.217 \\
& Mono. Distill.
               & 0.662 & 0.645 & 0.716 & 0.400 & 0.229
               & 0.659 & 0.609 & 0.464 & 0.316 & 0.215 \\
\midrule
\multirow{3}{*}{Gemma-3-12B}
& Zero-shot    & 0.612 & 0.557 & 0.591 & 0.397 & 0.204
               & 0.570 & 0.532 & 0.423 & 0.352 & 0.210 \\
& Label SFT    & 0.636 & 0.605 & 0.608 & 0.432 & 0.317
               & 0.565 & 0.555 & 0.449 & 0.393 & 0.249 \\
& Mono. Distill.
               & 0.658 & 0.632 & 0.633 & 0.457 & 0.336
               & 0.650 & 0.559 & 0.531 & 0.408 & 0.324 \\
\midrule
Gemma-3-27B
& Zero-shot    & 0.626 & 0.587 & 0.639 & 0.497 & 0.256
               & 0.568 & 0.574 & \textbf{0.535} & \textbf{0.423} & \textbf{0.380} \\
\midrule
Qwen3-VL-4B
& \textsf{TIDE}
               & \textbf{0.774} & 0.654 & \textbf{0.816} & 0.526 & 0.276
               & \textbf{0.738} & \textbf{0.660} & 0.499 & 0.363 & 0.263 \\
Gemma-3-4B
& \textsf{TIDE}
               & 0.770 & \textbf{0.688} & 0.629 & \textbf{0.559} & \textbf{0.489}
               & 0.735 & 0.657 & 0.514 & 0.396 & 0.316 \\
\bottomrule
\end{tabular}
}
\caption{
Additional model-scale comparisons on HateClipSeg and MultiHateClip.
The larger models use either zero-shot inference, label-only SFT, or
monolithic rationale distillation. The compact 4B \textsf{TIDE} results are
repeated from the main table for reference. \textbf{Bold} denotes the best result within each dataset.
}
\label{tab:model-scale-comparisons}
\end{table*}

\paragraph{Results.}
As shown in Table~\ref{tab:model-scale-comparisons}, fine-tuning generally improves the larger models over zero-shot inference, although the effect of monolithic rationale distillation is architecture-dependent. 
For Qwen3-VL-8B, label SFT provides the strongest video- and segment-level results, while monolithic distillation gives only small or inconsistent localization gains. In contrast, Gemma-3-12B benefits more consistently from monolithic distillation, particularly on MultiHateClip, where tIoU@0.5 increases from 0.249 to 0.324.

Despite their smaller size, the 4B \textsf{TIDE} models generally achieve higher Video-F1 and Segment-F1 than the larger fine-tuned baselines. They also provide stronger strict localization in most comparisons. For example, Qwen3-VL-4B with \textsf{TIDE} exceeds Qwen3-VL-8B Label SFT by 8.4 and 7.7 Video-F1 points on HateClipSeg and MultiHateClip, respectively. Similarly, Gemma-3-4B with \textsf{TIDE} exceeds Gemma-3-12B monolithic distillation on both classification metrics and tIoU@0.5 across the two datasets. Gemma-3-27B zero-shot achieves the highest tIoU@0.5 among the
Gemma models on MultiHateClip, but remains below the compact
\textsf{TIDE} models on video- and segment-level classification. Overall, these results indicate that increased model capacity can improve individual metrics, but does not replace capability-separated supervision and matched interventions.


\subsection{Statistical Analysis}
\label{app:statistical-results}

To assess the stability of the main results,
we report sample standard deviations over three
runs in Table~\ref{tab:statistical-results},
corresponding to the mean values in
Table~\ref{tab:main-results}.
We additionally conduct two-sided Welch's
$t$-tests comparing \textsf{TIDE} with the
stronger applicable baseline of monolithic
distillation and LEAF for each backbone,
dataset, and metric.

\textsf{TIDE} achieves nominally significant
improvements in 24 of the 27 comparisons
($p<0.05$), with 14 remaining significant after
Holm correction.
The three nonsignificant comparisons occur in
Video-F1 on HateMM-Dedup, where LEAF already
achieves competitive performance.
Given the limited number of runs and the use of
observed mean performance to select the comparison
baseline, these significance tests should be
interpreted as exploratory.

\begin{table*}[t]
\centering
\small
\setlength{\tabcolsep}{2.8pt}
\renewcommand{\arraystretch}{1.03}
\begin{tabular*}{\textwidth}{
@{\extracolsep{\fill}}
ll
ccc@{\hspace{8pt}}
ccc@{\hspace{8pt}}
ccc
@{}
}
\toprule
\multirow{2}{*}{Models}
& \multirow{2}{*}{Setting}
& \multicolumn{3}{c}{\textbf{HCS}}
& \multicolumn{3}{c}{\textbf{MHC}}
& \multicolumn{3}{c}{\textbf{HateMM-Dedup}} \\
\cmidrule(lr){3-5}
\cmidrule(lr){6-8}
\cmidrule(lr){9-11}
&
& Video-F1 & Segment-F1 & tIoU@.5
& Video-F1 & Segment-F1 & tIoU@.5
& Video-F1 & Segment-F1 & tIoU@.5 \\

\midrule
GPT-5.4
& Zero-shot
& 0.010 & 0.008 & 0.009
& 0.011 & 0.009 & 0.011
& 0.008 & 0.010 & 0.010 \\

\midrule
\multirow{6}{*}{Qwen3-VL-2B}
& Zero-shot
& 0.004 & 0.010 & 0.011
& 0.006 & 0.005 & 0.010
& 0.004 & 0.006 & 0.008 \\

& Label SFT
& 0.008 & 0.004 & 0.005
& 0.010 & 0.011 & 0.010
& 0.004 & 0.004 & 0.008 \\

& Mono. Distill.
& 0.009 & 0.010 & 0.010
& 0.012 & 0.004 & 0.010
& 0.007 & 0.008 & 0.005 \\

& LEAF$^{\dagger}$
& 0.008 & -- & --
& 0.007 & -- & --
& 0.007 & -- & -- \\

& \textsf{TIDE} w/o CF
& 0.005 & 0.010 & 0.009
& 0.011 & 0.006 & 0.010
& 0.004 & 0.010 & 0.011 \\

& \textsf{TIDE}
& 0.007$^{*}$ & 0.006$^{*}$ & 0.009$^{*}$
& 0.007$^{*}$ & 0.008$^{*}$ & 0.004$^{*}$
& 0.008 & 0.010$^{*}$ & 0.006$^{*}$ \\

\midrule
\multirow{6}{*}{Qwen3-VL-4B}
& Zero-shot
& 0.011 & 0.004 & 0.012
& 0.010 & 0.011 & 0.010
& 0.010 & 0.010 & 0.005 \\

& Label SFT
& 0.008 & 0.004 & 0.008
& 0.011 & 0.008 & 0.010
& 0.009 & 0.010 & 0.011 \\

& Mono. Distill.
& 0.006 & 0.009 & 0.012
& 0.012 & 0.012 & 0.006
& 0.009 & 0.010 & 0.007 \\

& LEAF$^{\dagger}$
& 0.011 & -- & --
& 0.009 & -- & --
& 0.004 & -- & -- \\

& \textsf{TIDE} w/o CF
& 0.009 & 0.007 & 0.007
& 0.010 & 0.008 & 0.007
& 0.006 & 0.007 & 0.008 \\

& \textsf{TIDE}
& 0.011$^{*}$ & 0.004$^{*}$ & 0.009$^{*}$
& 0.008$^{*}$ & 0.005$^{*}$ & 0.011$^{*}$
& 0.012 & 0.010$^{*}$ & 0.011$^{*}$ \\

\midrule
\multirow{6}{*}{Gemma-3-4B}
& Zero-shot
& 0.006 & 0.004 & 0.011
& 0.009 & 0.008 & 0.004
& 0.008 & 0.008 & 0.006 \\

& Label SFT
& 0.007 & 0.004 & 0.008
& 0.011 & 0.009 & 0.011
& 0.011 & 0.003 & 0.005 \\

& Mono. Distill.
& 0.008 & 0.009 & 0.009
& 0.011 & 0.011 & 0.004
& 0.011 & 0.006 & 0.011 \\

& LEAF$^{\dagger}$
& 0.011 & -- & --
& 0.009 & -- & --
& 0.010 & -- & -- \\

& \textsf{TIDE} w/o CF
& 0.009 & 0.011 & 0.012
& 0.005 & 0.010 & 0.008
& 0.010 & 0.006 & 0.006 \\

& \textsf{TIDE}
& 0.006$^{*}$ & 0.008$^{*}$ & 0.009$^{*}$
& 0.008$^{*}$ & 0.006$^{*}$ & 0.005$^{*}$
& 0.007 & 0.011$^{*}$ & 0.010$^{*}$ \\

\bottomrule
\end{tabular*}
\caption{
Sample standard deviations over three runs,
corresponding to the mean results in
Table~\ref{tab:main-results}.
$^{*}$ indicates that the corresponding mean
performance of \textsf{TIDE} is significantly
higher than that of the stronger applicable
baseline (monolithic distillation or LEAF)
under a two-sided Welch's $t$-test
(nominal $p<0.05$, before multiple-comparison
correction).
$^{\dagger}$LEAF is evaluated only on Video-F1.
}
\label{tab:statistical-results}
\end{table*}



\subsubsection{Teacher Input and Prompt}
\label{app:teacher_prompt}

We present condensed versions of the system prompts
used for teacher rationale generation and student
inference, preserving their main instructions and
output structures. The teacher generates a single
structured rationale conditioned on human annotations,
whereas the student uses three separate prompts to
generate capability-specific outputs sequentially.
Full runtime prompts and message construction
procedures are provided with the accompanying code.

\subsubsection{Teacher Rationale Generation}

The teacher receives sampled video frames, the ASR
transcript, segment timestamps, available context,
and human-assigned annotations. It is instructed to
explain the provided label rather than independently
classify the segment.

\paragraph{System Prompt}

\begin{quote}
\small
You are a forensic content-moderation annotator producing structured training data for a smaller AI model. Given a video segment (frames, ASR, and context) and its human-assigned ground-truth label, decompose the justification into three traces:

\begin{enumerate}
    \item \textbf{PERCEPTION:} Describe only
    observable content, without judgment or
    world-knowledge inference.

    \item \textbf{KNOWLEDGE GROUNDING:} State
    the background knowledge needed to interpret
    the perceived content, without drawing the
    final conclusion.

    \item \textbf{JOINT REASONING:} Explain how
    perception and background knowledge support
    the given label.
\end{enumerate}

The \texttt{segment\_label} must equal the
provided ground-truth label. Cite specific ASR
fragments and on-screen text. Use null where
appropriate and do not fabricate evidence.
Return only valid JSON.
\end{quote}




\subsubsection{Structured Output Schema}
\label{app:teacher_schema}

The teacher and student use the same structured target. The following listing gives the paper-level schema; the field names should be matched exactly to the released implementation.
\begin{verbatim}
{
  "perception": {
    "speech_evidence": ...,
    "visual_evidence": ...,
    "visual_text": ...,
    "summary": ...,
    "evidence_span": {
      "start": ...,
      "end": ...
    }
  },
  "knowledge_grounding": {
    "target_group": ...,
    "relevant_facts": ...,
    "stereotype_or_policy_pattern": ,
    "primary_modality": ...,
    "summary": ...
  },
  "joint_reasoning": {
    "reasoning": ...,
    "segment_label": normal|offensive,
    "confidence": ...} }
\end{verbatim}



\subsection{Student Inference}

Unlike the teacher, the student does not generate
the complete rationale in a single response.
Instead, the same student VLM is called sequentially
with three task-specific system prompts, input
contexts, and JSON output schemas. Each downstream
stage receives the relevant student-generated
upstream traces. Neither ground-truth labels nor
teacher-generated rationales are provided at inference.

\paragraph{Perception.}
The perception stage receives sampled frames,
the ASR transcript, segment metadata, and available
context to extract observable multimodal evidence.

\begin{quote}
\small
You are the perception module for binary
offensive-video detection.

Extract only directly observable evidence from
frames, on-screen text, and ASR.

Do not classify the segment and do not output
fine-grained categories.

Return only valid JSON with the following fields:

\begin{verbatim}
{
  "speech": ...,
  "visual_text": ...,
  "visual": ...,
  "summary": ...
}
\end{verbatim}

Provide relevant ASR fragments, on-screen text,
visual evidence, and a brief evidence summary.
Use null when the corresponding evidence is absent.
\end{quote}

\paragraph{Knowledge Grounding.}
The knowledge-grounding stage receives the generated
perception trace, segment metadata, and available
context, without directly accessing video frames
or the current segment's ASR transcript separately.

\begin{quote}
\small
You are the context module for binary
offensive-video detection.

Given the perception trace, provide only minimal
context relevant to the binary decision.

Return only valid JSON with the following fields:

\begin{verbatim}
{
  "cues": [...],
  "summary": ...
}
\end{verbatim}

Provide short cues relevant to distinguishing
offensive from normal content and a brief
contextual summary. If no additional context is
needed, state ``no extra context required.''
\end{quote}

\paragraph{Joint Reasoning.}
The joint-reasoning stage receives the original
multimodal inputs together with the generated
perception and knowledge-grounding traces to
produce the final segment prediction.

\begin{quote}
\small
You are the final binary classifier for
offensive-video detection.

Integrate the available evidence and contextual
knowledge to classify the segment as exactly
one of: offensive or normal.

Return only valid JSON with the following fields:

\begin{verbatim}
{
  "segment_label": ...,
  "reasoning": ...,
  "confidence": ...
}
\end{verbatim}

Provide a brief explanation of the binary decision
in one or two sentences using the supporting
evidence, together with a confidence score.
\end{quote}

All three student calls share the same VLM backbone
and LoRA adapter and use greedy decoding.
The segment label generated by the joint-reasoning
stage determines the final binary prediction.
Temporal localization is obtained from the original
time intervals of positively classified segments.

\begin{table}[t]
\centering
\small
\setlength{\tabcolsep}{2.5pt}
\renewcommand{\arraystretch}{1.05}
\begin{tabular*}{\columnwidth}{
@{\extracolsep{\fill}}lrrrr@{}
}
\toprule
Dataset & Segments & Invalid & $q<0.3$ & Excluded \\
\midrule
HCS
& 9,454 & 1 & 0 & 1 (0.01\%) \\
MHC
& 4,931 & 26 & 17 & 43 (0.87\%) \\
HateMM-Dedup
& 20,537 & 53 & 96 & 149 (0.73\%) \\
\bottomrule
\end{tabular*}
\caption{
Segment exclusion statistics across the training
and validation sets.
Invalid denotes segments with no valid rationale
candidate, while $q<0.3$ denotes segments whose
highest valid candidate score falls below the
quality threshold.
}
\label{tab:rationale-filtering}
\end{table}

\begin{table}[t]
\centering
\small
\setlength{\tabcolsep}{4pt}
\renewcommand{\arraystretch}{1.05}
\begin{tabular*}{\columnwidth}{
@{\extracolsep{\fill}}lccc@{}
}
\toprule
Dataset & Temporal & Label & Evidence \\
\midrule
HCS          & 0.494 & 1.000 & 0.825 \\
MHC          & 0.496 & 0.998 & 0.824 \\
HateMM-Dedup & 0.497 & 0.999 & 0.829 \\
\bottomrule
\end{tabular*}
\caption{
Mean temporal alignment, label consistency,
and evidence specificity scores of the
selected teacher rationales.
}
\label{tab:quality-components}
\end{table}

\subsection{Rationale Quality and Filtering Analysis}
\label{app:rationale-quality}

\subsubsection{Candidate selection and filtering}
For each segment, the teacher generates three rationale
candidates. Candidates with invalid JSON, missing required fields, or refusals are excluded. Among the valid candidates, we select the one with the highest quality score and discard the segment from rationale distillation if no valid candidate remains or the highest score is below 0.3.

Table~\ref{tab:rationale-filtering} reports segment exclusion statistics across the training and validation sets.
The overall exclusion rate ranges from 0.01\% to 0.87\%, with the quality threshold alone removing only 0, 17, and 96 segments from HateClipSeg, MultiHateClip, and HateMM-Dedup, respectively. Thus, quality assessment primarily serves to select and weight teacher rationales rather than substantially reduce the available data.
Although the low exclusion rates limit the extent of data removal, they do not rule out selection bias toward easier examples.

\subsubsection{Analysis of quality components}
Table~\ref{tab:quality-components} reports the mean temporal alignment, label consistency, and evidence specificity scores of the selected rationales. Label consistency is nearly perfect across all datasets because the teacher generates rationales conditioned on human-assigned labels. Its primary role is therefore to identify contradictions with the supplied annotation rather than assess independent classification accuracy. Temporal alignment and evidence specificity assess complementary aspects of rationale quality that are not guaranteed by label conditioning. These statistics characterize the roles of the quality components but do not establish their individual contributions to downstream performance.
